\documentclass[sigconf]{acmart}

\usepackage{booktabs}
\usepackage{algorithm}
\usepackage{algpseudocode}

\graphicspath{{figures/}}

\copyrightyear{2026}
\acmYear{2026}
\setcopyright{cc}
\setcctype{by}
\acmConference[ICCAD '26]{IEEE/ACM International Conference on Computer-Aided Design}{November 08--12, 2026}{San Jose, CA, USA}
\acmBooktitle{IEEE/ACM International Conference on Computer-Aided Design (ICCAD '26), November 08--12, 2026, San Jose, CA, USA}
\acmDOI{10.1145/3831252.3834255}
\acmISBN{979-8-4007-2873-0/2026/11}

\begin{document}

\title[Spikes as Needed]{Spikes as Needed: Energy-Efficient and Noise-Robust Distributed Neuromorphic Encoding}

\author{Yuchen Yuan}
\orcid{0009-0000-2544-356X}
\affiliation{\institution{George Mason University}\city{Fairfax}\state{VA}\country{USA}}
\email{yyuan21@gmu.edu}

\author{Alberta Dadeboe}
\orcid{0000-0002-5464-7681}
\affiliation{\institution{Virginia Tech}\city{Blacksburg}\state{VA}\country{USA}}
\email{albertaod@vt.edu}

\author{Ramashish Gaurav}
\orcid{0009-0005-8494-7342}
\affiliation{\institution{Virginia Tech}\city{Blacksburg}\state{VA}\country{USA}}
\email{rgaurav@vt.edu}

\author{Youzuo Lin}
\orcid{0000-0001-7337-6760}
\affiliation{\institution{University of North Carolina at Chapel Hill}\city{Chapel Hill}\state{NC}\country{USA}}
\email{yzlin@unc.edu}

\author{Yang (Cindy) Yi}
\orcid{0000-0002-1354-0204}
\affiliation{\institution{Virginia Tech}\city{Blacksburg}\state{VA}\country{USA}}
\email{yangyi8@vt.edu}

\author{Lei Yang}
\orcid{0000-0002-0646-440X}
\affiliation{\institution{George Mason University}\city{Fairfax}\state{VA}\country{USA}}
\email{lyang29@gmu.edu}

\renewcommand{\shortauthors}{Yuan et al.}

\begin{abstract}
Scientific sensing tasks such as seismic inversion stream raw waveforms from distributed sensor arrays at rates that saturate the wireless uplink of a centralized workflow.
A recent hardware-physics co-guided distributed design~\cite{yuan2026epic} closes this bandwidth wall by deploying a compact convolutional neural network (CNN) encoder per edge node, but shifts the binding constraint from communication to per-node energy.
Shrinking the CNN on a general-purpose edge CPU does not recover the energy budget: sparsity at the algorithm level cuts latency, not watts.
Energy proportionality instead requires a primitive whose output is inherently sparse \emph{and} a substrate whose power scales with that sparsity.
We therefore replace the dense CNN encoder with a spiking neural network of leaky integrate-and-fire neurons that fire only at threshold crossings (\emph{spikes as needed}) on a neuromorphic substrate charging synaptic operations per spike, not per clock tick.
On the 10 OpenFWI benchmarks the SNN encoder retains 94.1\% of CNN reconstruction quality at 8.5\% average firing rate.
On an 8-receiver Loihi~2 deployment the chip running the spike-driven stages consumes 17.7\,mJ per inference, about $9{\times}$ below the matched-receiver Raspberry Pi~5 baseline of 162\,mJ ($31{\times}$ in dynamic energy alone); with the host-side stem and readout and the host--neurocore link included, the complete node consumes 48\,mJ, $3.4{\times}$ below the Pi~5 node ($5.6{\times}$ in dynamic energy), at a latency well within the acquisition window.
Beyond energy, the same LIF membrane attenuates sensor noise before it can reach the spike threshold, so the encoder surpasses the CNN baseline on all 10 datasets under 10\,dB sensor noise.
The substrate-agnostic decoder admits any CNN/SNN mix, within a few pp of the all-CNN baseline on easy-to-moderate scenes, enabling both gradual migration across the array and per-window mode switching within a node as field conditions evolve.
\end{abstract}

\ccsdesc[500]{Computing methodologies~Neural networks}
\ccsdesc[500]{Hardware~Emerging technologies~Biology-related information processing}
\ccsdesc[300]{Computer systems organization~Embedded systems}

\keywords{Spiking neural network, neuromorphic computing, edge inference, energy proportionality, distributed sensing}

\maketitle

\section{Introduction}
\label{sec:intro}

Distributed sensor arrays for scientific sensing face a communication bottleneck: every remote receiver continuously produces multi-channel waveforms, and a centralized workflow that ships all raw channels to a server saturates the uplink bandwidth and pays prohibitive latency and energy overhead~\cite{yuan2026epic}.
Full waveform inversion (FWI) is our canonical instance: the task is to reconstruct a 2-D subsurface velocity map from multi-channel seismic recordings. Data-driven approaches on benchmarks such as OpenFWI~\cite{openfwi,wu2019inversionnet} achieve state of the art but are trained and evaluated in this centralized regime, with all waveforms moved to a server before inference.

A hardware-physics co-guided design~\cite{yuan2026epic} partitions the network so that each edge node runs a compact encoder and sends only a per-window latent token to a central decoder, reducing communication cost by $33.8{\times}$ while matching or improving the fidelity of a centralized pipeline, demonstrated end-to-end on Raspberry Pi~5 nodes.
The win carries a new cost: once communication is balanced, the edge encoder inherits the tightest power envelope in the system, and energy, not accuracy, becomes the binding constraint.

Table~\ref{tab:pi5_energy} quantifies that envelope on a Raspberry Pi~5~\cite{rpi5} using the CNN encoder of~\cite{yuan2026epic}.
A 1-receiver instance draws 75\,mJ per sample and a 10-receiver instance 186\,mJ.
Scaling from 1 to 10 receivers increases the MAC count by $7.76{\times}$, yet the measured inference power $P_{\mathrm{inf}}$ changes by only ${\approx}12\%$; the $2.5{\times}$ span in per-sample energy instead tracks the latency ratio ($30.6/13.8 = 2.2\times$).
On a general-purpose edge CPU the core reaches its boost frequency under load and then holds it regardless of the specific MAC count, so adding more work lengthens the run rather than raising the instantaneous draw.
A four-cell 18650 pack~\cite{samsung30q} with $43.2$\,Wh of usable capacity driving a Pi~5 at a $1$\,Hz inference cadence therefore sustains only ${\approx}16$\,h between recharges, and shrinking the CNN does not help: fewer MACs on a general-purpose edge CPU buys slack wall time, never slack power.
Stretching the autonomy between recharges requires more than a smaller model on the same hardware.

\begin{table}[t]
\caption[CNN encoder inference on Raspberry Pi 5]{CNN encoder of~\cite{yuan2026epic} on Raspberry Pi~5~\cite{rpi5}: total energy per sample from the onboard PMIC over the inference window at thermal steady state ($P_{\mathrm{idle}}{=}2.64$\,W). Autonomy assumes continuous monitoring at one 1000-step window per second, average draw $\bar P = P_{\mathrm{idle}} + E_{\mathrm{inf}}\cdot 1\,\mathrm{Hz}$, and a 4-cell 18650 pack (4$\times$Samsung INR18650-30Q~\cite{samsung30q}, 43.2\,Wh), $t_{\mathrm{bat}} = 43.2\,\text{Wh}/\bar P$. Board idle dominates, so autonomy stays near 16\,h regardless of receiver count.}
\label{tab:pi5_energy}
\centering
\footnotesize
\setlength{\tabcolsep}{3pt}
\begin{tabular}{@{}rrrrrr@{}}
\toprule
\textbf{Recv} & \textbf{MACs (M)} & \textbf{$P_{\mathrm{inf}}$ (W)} & \textbf{Latency (ms)} & \textbf{$E_{\mathrm{inf}}$ (mJ)} & \textbf{$t_{\mathrm{bat}}$ (h)} \\
\midrule
 1 &  31.2 & 5.45 & 13.8 &  74.7 & 15.91 \\
 3 &  76.2 & 5.53 & 17.9 &  97.4 & 15.78 \\
 5 & 126.8 & 5.66 & 22.7 & 127.1 & 15.61 \\
 8 & 191.2 & 5.99 & 27.3 & 162.3 & 15.42 \\
10 & 241.8 & 6.08 & 30.6 & 185.9 & 15.29 \\
\bottomrule
\end{tabular}
\end{table}

Noise adds a second binding constraint.
Field-deployed arrays are continuously exposed to ambient vibration, analog front-end thermal noise, and finite-resolution digitization, all of which couple into the input waveforms; a design that tightens the energy envelope but collapses on noisy input is as unusable for autonomous monitoring as one that reconstructs perfectly and drains the battery in half a shift.

Meeting both calls for system-level co-design: a computational primitive whose work scales with the actual signal content, and a silicon substrate whose power scales with that work --- the defining principle of \emph{neuromorphic hardware}.
Section~\ref{sec:requirements} develops both requirements; neither change alone is sufficient.
Only their intersection gives an encoder that emits \emph{spikes as needed}: the LIF threshold fires on signal-driven evidence while the same leaky integration attenuates sensor noise before it can reach the threshold, so energy efficiency and noise robustness both fall out of one mechanism.
We instantiate this encoder on Intel Loihi~2~\cite{davies2021loihi,orchard2021loihi2}, Intel's second-generation neuromorphic processor whose asynchronous neurocores advance with workload rather than a fixed clock and expose programmable neuron dynamics via on-core microcode.

\textbf{Contributions.}
\emph{(i) A system framing for distributed scientific sensing.}
We identify per-node edge energy and sensor-noise robustness as two simultaneously binding constraints for a field-deployed encoder.
Measured Raspberry~Pi~5 data shows that a smaller model alone cannot close the energy gap: a general-purpose edge CPU holds boost frequency whenever compute is pending, so reduced MAC counts shorten the run without lowering the instantaneous draw.
\emph{(ii) A substrate-aware spiking edge architecture.}
We propose a per-channel LIF encoder whose integrate-and-fire primitive is input-dependent by construction and whose leaky integration additionally attenuates sensor noise, paired with a host--neurocore partition that maps every spike-driven stage to Intel Loihi~2 while leaving continuous-valued stages on the host CPU.
At $8.5\%$ average firing rate the encoder cuts synaptic operations by $11.8{\times}$ and retains $94.1\%$ of the CNN baseline's reconstruction quality across 10 OpenFWI benchmarks while surpassing that baseline on all 10 datasets under $10$\,dB sensor noise; to our knowledge this is the first such demonstration for distributed scientific sensing.
\emph{(iii) Measured silicon advantages on Loihi~2.}
On physical Intel Loihi~2 silicon the chip running the spike-driven stages of the 8-receiver encoder consumes $17.7$\,mJ per inference, roughly $9{\times}$ below the matched-receiver CNN baseline on Raspberry~Pi~5 and $31{\times}$ below in dynamic energy.
With every node component measured (host stem and readout, host--neurocore link, neurocores, and static board power), the complete SNN node consumes $48$\,mJ, $3.4{\times}$ below the CNN node in total and $5.6{\times}$ below in dynamic energy.
\emph{(iv) A heterogeneous edge mixer.}
The central cross-attention decoder is substrate-agnostic, supporting arbitrary mixes of CNN and SNN edge nodes within a few pp of the all-CNN baseline on easy-to-moderate scenes; operators can migrate incrementally without replacing the whole edge fleet at once.

\section{Background and Related Work}
\label{sec:background}

\begin{table}[!htbp]
\caption[Positioning across four key dimensions]{Positioning across four key dimensions.
$\dagger$\,Energy characterized on Loihi~2~\cite{orchard2021loihi2}.}
\label{tab:positioning}
\centering
\footnotesize
\begin{tabular}{@{}lcccc@{}}
\toprule
& SNN & Sci.\ inv. & Distrib. & Neurom. \\
\midrule
Yin et al.~\cite{yin2021spiking} & \checkmark & $\times$ & $\times$ & $\times$ \\
Fang et al.~\cite{fang2021plif} & \checkmark & $\times$ & $\times$ & $\times$ \\
Song et al.~\cite{jiang2024esdnet} & \checkmark & $\times$ & $\times$ & $\times$ \\
Wu \& Lin~\cite{wu2019inversionnet} & $\times$ & \checkmark & $\times$ & $\times$ \\
Yuan et al.~\cite{yuan2026epic} & $\times$ & \checkmark & \checkmark & $\times$ \\
\textbf{This work} & \checkmark & \checkmark & \checkmark & \checkmark$^\dagger$ \\
\bottomrule
\end{tabular}
\end{table}

\textbf{Spiking neuron dynamics.}
The leaky integrate-and-fire (LIF) neuron maintains a membrane potential $u[t]$ that integrates its input and decays over time:
\begin{align}
u[t] &= \beta \cdot u[t{-}1] \cdot (1-s[t{-}1]) + I[t] \label{eq:lif_mem}\\
s[t] &= \Theta\!\left(u[t] - \theta\right) \label{eq:lif_spike}
\end{align}
where $\beta\in(0,1)$ is the decay factor, $\theta>0$ the firing threshold, $I[t]$ the input at step $t$, and $\Theta(\cdot)$ the Heaviside step function.
Upon firing ($s[t]{=}1$), the membrane resets to zero.
The decay factor $\beta$ governs temporal memory: large $\beta$ retains long-range context; small $\beta$ tracks rapid transients.
Since $\Theta$ is non-differentiable, training relies on surrogate gradients~\cite{neftci2019surrogate}, substituting a smooth function for $\partial s/\partial u$ during backpropagation through time.
Making $\beta$ and $\theta$ learnable, whether per layer~\cite{fang2021plif}, per channel~\cite{yao2022glif}, or with adaptive factors~\cite{zhang2025dalif}, substantially improves temporal representation.

\textbf{Neuromorphic energy model.}
On neuromorphic processors such as Loihi~2~\cite{davies2021loihi,orchard2021loihi2}, TrueNorth~\cite{akopyan2015truenorth}, and SpiNNaker~\cite{furber2014spinnaker}, synaptic operations execute only upon spike arrival.
Following the SynOps framework~\cite{lemaire2022synops}, the synaptic energy of an SNN layer with $n$ neurons, fan-out $F$, firing rate $r$, over $T$ time steps is:
\begin{equation}
E_{\mathrm{SNN}} = n \cdot F \cdot r \cdot T \cdot E_{\mathrm{AC}}
\label{eq:synops}
\end{equation}
where $E_{\mathrm{AC}}$ is the per-accumulate energy of the target neuromorphic substrate.
The firing rate $r$ is the only input-dependent term and governs how much synaptic work is actually incurred.
A dense CNN layer, by contrast, executes multiply-accumulate (MAC) operations at every time step, each costing $E_{\mathrm{MAC}} \approx 4.6$\,pJ at 45\,nm~\cite{horowitz2014energy}.

\textbf{SNN for temporal and image tasks.}
SNNs reach competitive accuracy on temporal tasks such as event-based gesture recognition~\cite{amir2017low} and time-domain signal classification~\cite{yin2021spiking}, and learnable neuron dynamics (PLIF~\cite{fang2021plif}, GLIF~\cite{yao2022glif}, DA-LIF~\cite{zhang2025dalif}) close the gap with conventional networks.
Recent work has extended SNNs to image restoration: deraining~\cite{jiang2024esdnet} and denoising~\cite{jaouen2023spiden} demonstrate that SNNs can produce continuous image outputs with competitive quality.
Henkes et al.~\cite{henkes2024snn_regression} and Stoffel and Tandale~\cite{stoffel2024snn_neuromorphic} applied SNNs to nonlinear regression on physical systems and neuromorphic processors.
However, these efforts address single-device settings with spatial image inputs; none targets distributed edge deployment with temporal sensor data, where LIF temporal dynamics are physically meaningful.

\textbf{Deep learning for scientific inverse problems.}
Data-driven FWI with CNNs~\cite{wu2019inversionnet} reaches strong quality on standard benchmarks~\cite{openfwi}, and Yuan et al.~\cite{yuan2026epic} moved it to distributed edge inference, deploying CNN encoders on Raspberry Pi~5 devices at $33.8\times$ lower communication cost; the dense CNN encoders, however, remain energy-intensive at the edge.

\textbf{Gap.}
As Table~\ref{tab:positioning} summarizes, no prior work combines SNN-based encoding with scientific inverse problems, distributed edge deployment, and neuromorphic hardware, although the four are coupled: inverse problems produce high-dimensional continuous outputs that demand temporal processing, and distributed deployment imposes per-device energy constraints that motivate neuromorphic hardware and hence spike-driven computation.

\section{System Design and Workflow}
\label{sec:system_design}

\textbf{Problem definition.}
Given a distributed edge array of $N$ nodes with per-node energy budget $B_E$ per inference, an end-to-end latency budget $T_{\mathrm{frame}}$, and a reconstruction-quality target $Q_{\min}$ that must be met under additive sensor noise down to $\mathrm{SNR}_{\min}$, and given that each node integrates both a conventional host processor and a neuromorphic coprocessor on the same board, the system to be designed comprises:
\emph{(a)}~an encoder implementation for each substrate $m\in\{\mathrm{CNN},\mathrm{SNN}\}$,
\emph{(b)}~a substrate-agnostic central decoder that reconstructs the velocity map from any mix of encoder outputs, and
\emph{(c)}~a per-node runtime substrate-selection rule $m_i(t)$ that chooses the substrate for the next inference window based on the current noise estimate $\mathrm{SNR}_i(t)$ and remaining energy $B_i(t)$,
such that at every window
(i)~$E_{\mathrm{node}}\leq B_E$,
(ii)~$L\leq T_{\mathrm{frame}}$, and
(iii)~$Q\geq Q_{\min}$ for all $\mathrm{SNR}\geq\mathrm{SNR}_{\min}$,
where $E_{\mathrm{node}}$ is the per-sample energy of one edge node, $L$ the end-to-end latency from acquisition to reconstruction, $Q$ the reconstruction quality measured as SSIM, and $\mathrm{SNR}$ the input signal-to-noise ratio.
The per-node energy budget $B_E$ is the binding constraint: edge nodes operate on tight power envelopes, whereas the central node runs on a compute- and power-rich back-end, so the optimization pressure concentrates at the edge.

\subsection{Design Challenge and Requirements}
\label{sec:requirements}

Section~\ref{sec:intro} identified two constraints that bind the edge encoder simultaneously: a general-purpose edge CPU cannot convert algorithmic sparsity into power savings (Table~\ref{tab:pi5_energy}), and ambient sensor noise limits reconstruction quality.
This section develops the two requirements any encoder must satisfy to survive both, neither achievable by an isolated change to the algorithm or the hardware; their synthesis is \emph{spikes as needed}, which Section~\ref{sec:method} realizes as a specific architecture.

\textbf{Requirement 1: An input-dependent computational primitive.}
\label{sec:req1}

\begin{figure}[!htbp]
  \centering
  \includegraphics[width=0.9\columnwidth]{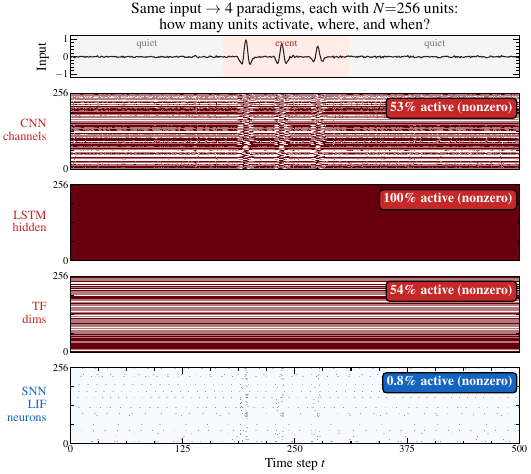}
  \Description{Five stacked raster panels on a shared time axis: a burst input with quiet intervals on either side, then activity maps of a CNN, an LSTM, a Transformer, and an LIF layer with 256 units each. The three dense models are almost fully active at every time step, while the LIF panel is nearly blank except for sparse spikes during the burst.}
  \caption{Same burst input through four paradigms ($256$ units each); ``active'' is the fraction of (unit, time step) cells with nonzero output. CNN, LSTM, and Transformer keep $53$--$100\%$ of cells active everywhere; the LIF layer fires at $0.8\%$, concentrated during the event.}
  \label{fig:paradigm_zoo}
\end{figure}

\begin{figure}[!htbp]
  \centering
  \includegraphics[width=0.9\columnwidth]{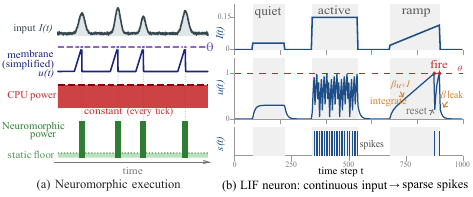}
  \Description{Two panels. Left: a continuous input drives a membrane potential toward a threshold; a CPU power bar is constant at every tick, while the neuromorphic power bar is nonzero only at threshold crossings and sits on a small floor in between. Right: LIF membrane and spike traces over a quiet phase with no spikes, an active phase with dense spikes, and a ramp phase with two spikes.}
  \caption{The LIF primitive and its hardware substrate.
  \textbf{(a)}~Execution model contrast. A continuous input drives membrane $u[t]$ toward the firing threshold $\theta$; a CPU draws power at every tick regardless, while a neuromorphic substrate draws power only when $u$ crosses $\theta$ and sits on a small static floor in between.
  \textbf{(b)}~LIF dynamics on a three-phase test input (quiet, active burst, slow ramp); the membrane retains sub-threshold information even when no spike is emitted.}
  \label{fig:lif_primitive}
\end{figure}

The first requirement concerns what the encoder computes.
Dense primitives (convolutions, recurrent gates, self-attention) apply the same matrix operation at every time step regardless of signal content: whether the sensor is recording a seismic arrival or pure silence, each unit still evaluates every weight.
A primitive whose work \emph{scales with the signal itself} (computing less when the sensor is quiet and more when events arrive) is required before any hardware-level savings are possible.

The leaky integrate-and-fire neuron of Eqs.~\ref{eq:lif_mem}--\ref{eq:lif_spike} is the canonical activation primitive that meets this requirement at the unit level: it accumulates sub-threshold input without emitting any output, and only when the accumulated evidence crosses the learned threshold $\theta$ does a binary spike $s[t]{=}1$ propagate downstream.
Figure~\ref{fig:paradigm_zoo} makes the gap concrete: on the same quiet--event--quiet burst that characterizes sensor recordings, a CNN, LSTM, and Transformer each keep $53$--$100\%$ of their units producing nonzero output at every time step, while an LIF layer fires at $0.8\%$, concentrated inside the event window.
The selectivity is a property of the threshold primitive, not of training.

Figure~\ref{fig:lif_primitive}(b) shows one channel on a three-phase test input: the quiet interval produces no output, the active burst produces dense spikes that track the signal, and the slow ramp produces exactly two spikes at its two threshold crossings, so one primitive handles idle monitoring, event detection, and slow environmental drift.

\emph{A dual-use property of the same primitive.}
The membrane recurrence $u[t] = \beta\,u[t{-}1] + I[t]$ is a first-order leaky integrator, so $\beta$ does double duty: it sets each channel's work-per-event behavior, and it sets a per-channel temporal smoothing.
Sensor noise is averaged inside the membrane's temporal integration window, while signal content matching the channel's temporal tuning, whether brief or sustained, accumulates toward the threshold and drives firing.
A spike is therefore emitted when signal pushes the membrane across threshold but not when the would-be driver is only noise, so one primitive satisfies both constraints at once; Section~\ref{sec:experiments} measures this attenuation on real test data at $10\,\mathrm{dB}$.

\textbf{Requirement 2: An event-driven compute substrate.}
\label{sec:req2}

Requirement 1 is necessary but not sufficient.
On a general-purpose edge CPU the cores draw boost-frequency power for the entire inference window regardless of how many spikes the LIF primitive emits; the hardware has no mechanism to reward sparsity, which is exactly what Table~\ref{tab:pi5_energy} shows on the Pi~5.

The second requirement is therefore that the silicon itself be event-driven, charging synaptic operations per spike arrival rather than per clock tick, as Loihi~2, TrueNorth, and SpiNNaker do (Section~\ref{sec:background}): a neuron that receives no spike consumes no synaptic energy, so dynamic energy scales with total spike count rather than with the number of neurons or time steps (Figure~\ref{fig:lif_primitive}(a)).

\textbf{Synthesis: a forced host--neurocore partition.}
\label{sec:synthesis}

Put the two requirements together and the architecture has one natural shape.
The stages that produce continuous features (the channel-expansion conv stem and the readout projection) belong on a conventional host; they carry real numbers, not spikes, and gain no energy benefit from an event-driven substrate.
Every stage in between operates on binary spikes and therefore belongs on neuromorphic silicon, where synaptic work is charged only upon spike arrival.
Section~\ref{sec:method} realizes the partition as an encoder of $13.99$\,M parameters, with the conv stem and readout projection on a host CPU and the three spike-driven layers mapped to Intel Loihi~2 neurocores.

\begin{algorithm}[!t]
\caption{Runtime substrate selection at edge node $i$}
\label{alg:runtime_mode}
\small
\begin{algorithmic}[1]
\Require $\mathrm{SNR}_i(t)$, $B_i(t)$; thresholds $B_{\mathrm{low}}$, $\mathrm{SNR}_{\mathrm{low}}$
\Ensure $m_i(t) \in \{\mathrm{CNN}, \mathrm{SNN}\}$
\If{$B_i(t) < B_{\mathrm{low}}$}
  \State \Return $\mathrm{SNN}$ \Comment{energy-limited}
\ElsIf{$\mathrm{SNR}_i(t) < \mathrm{SNR}_{\mathrm{low}}$}
  \State \Return $\mathrm{SNN}$ \Comment{noise-limited}
\Else
  \State \Return $\mathrm{CNN}$ \Comment{clean, energy-abundant}
\EndIf
\end{algorithmic}
\end{algorithm}

\subsection{Workflow}
\label{sec:method}

\begin{figure*}[!tb]
  \centering
  \includegraphics[width=0.88\textwidth]{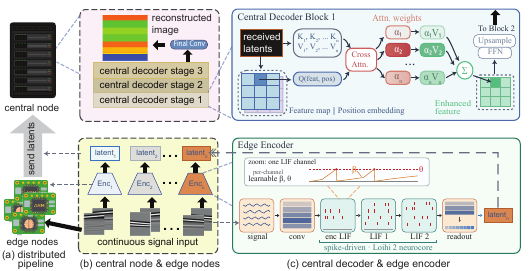}
  \Description{Block diagram. Edge nodes on the left, each a small board with a host CPU and a neuromorphic coprocessor, send latent tokens upward to a central server running three decoder stages and a final convolution. A decoder-block detail shows a position-aware feature-map query attending over the received latents. An edge-encoder detail shows signal, conv stem, encoding LIF, two LIF layers, and readout, with the spike-driven stages marked as running on Loihi 2 neurocores.}
  \caption{System overview.
  \textbf{(a)}~Distributed pipeline: each of $N$ edge nodes compresses its local waveform window into a $d$-dimensional latent token; a central multi-stage cross-attention decoder reconstructs the velocity map from any mix of encoder outputs.
  \textbf{(b)}~Each edge device carries a host CPU and a neuromorphic coprocessor on one board; the central node runs fusion and decoding on a compute-rich back-end.
  \textbf{(c)}~\emph{Decoder block}: a position-aware feature-map query attends over the $N$ edge latents (keys $K_i$, values $V_i$, weights $\alpha_i$), followed by FFN and upsampling. \emph{Edge encoder}: conv stem $\to$ encoding LIF $\to$ two ChannelLIF layers $\to$ membrane-augmented readout; the spike-driven stages run on Loihi~2 neurocores, the continuous-valued stem and readout on the host. \emph{Inset}: one LIF channel with learnable $\beta$ and $\theta$.}
  \label{fig:architecture}
\end{figure*}

\textbf{Distributed pipeline.}
Figure~\ref{fig:architecture}(a) shows the distributed pipeline.
$N$ edge nodes each manage a local group of $R$ receivers; every node runs an independent encoder that compresses the waveform window from its receivers into a latent token $\mathbf{z}_i \in \mathbb{R}^{d}$, with no cross-node exchange during encoding.
The $N$ tokens are sent to the central node, where a self-attention module fuses them into a global summary token.
From this summary, a cross-attention decoder reconstructs the velocity map through a progressive upsampling path that starts from a coarse feature map.
At each decoder stage and every feature-map location, a cross-attention step uses the local feature as a query against the $N$ edge tokens, so different regions of the reconstruction adaptively pull from different edge nodes (Figure~\ref{fig:architecture}(c)).
Because all encoders share the same token interface, edge nodes are interchangeable at the component boundary: any node can host an SNN encoder mapped to Loihi~2 or a CNN encoder on a CPU/GPU substrate.
The central side sees only tokens, independent of their source, so operators can migrate from CNN to SNN one node at a time (Section~\ref{sec:experiments}).
The SNN encoder replaces the CNN encoder at each edge node with comparable parameter count; the critical difference is not model size but the spike-driven versus dense computation pattern (Figure~\ref{fig:architecture}(c)).

\textbf{Temporal pooling and conv stem.}
A stride-$8$ average pooling layer reduces the raw waveform to $T$ pooled time steps.
A convolutional stem with GELU activation then lifts the pooled waveform into a continuous feature tensor that feeds the spike-driven tail.

\textbf{Encoding LIF.}
The conv stem produces continuous-valued features.
An encoding LIF layer with per-channel learnable $\beta$ and $\theta$ converts these features to binary spikes, so every downstream stage operates on events and can run on neuromorphic hardware.

\textbf{Per-channel LIF (ChannelLIF).}
Temporal sensor data carries information at multiple time scales, from fast transients to slow reflections many steps later.
Each ChannelLIF channel has its own learnable $\beta$ and $\theta$, so different channels can tune to different time constants.
Two such layers are stacked, each a temporal convolution followed by per-channel LIF dynamics.

\textbf{Membrane-augmented readout.}
Binary spikes discard sub-threshold amplitude information.
To partially recover it, the readout combines spikes with the final membrane potential via a learnable per-channel gate, $\mathbf{z} = \mathbf{s} + \sigma(g) \cdot \mathbf{m}$, where $\sigma$ is the sigmoid and $g$ a learnable per-channel logit.
A temporal attention then collapses the $T$-step sequence to a single time point, followed by a linear projection to the $d$-dimensional latent token per split.

\textbf{Host--neurocore deployment split.}
The non-spiking stages (conv stem and readout projection) execute on a conventional host processor.
The spike-driven stages (encoding LIF and two ChannelLIF layers) map to neuromorphic neurocores, where the synaptic operation count scales linearly with firing rate.
The same host silicon that runs the SNN's non-spiking stages can also run the full CNN encoder when CNN mode is selected, so switching modes requires no additional hardware: the Loihi~2 neurocores are simply gated into or out of the pipeline.

\textbf{Runtime substrate selection.}
Component~(c) of the problem definition is a per-window decision.
The controller reads the current noise estimate $\mathrm{SNR}_i(t)$ and remaining energy $B_i(t)$ and picks SNN when either is tight, exploiting its spike-driven energy profile and integration-based noise tolerance; otherwise it picks CNN for its clean-condition lead.
Algorithm~\ref{alg:runtime_mode} formalizes the rule at one-window granularity.
The noise estimate comes from the acquisition window itself: before the seismic arrival each receiver records only ambient noise, so the pre-arrival interval gives the noise power, and a short-term/long-term average (STA/LTA) ratio marks the signal onset.
The estimate costs a few sliding-window RMS computations on the host, about $0.01\%$ of the per-window node energy.
In deployment the threshold is wrapped in a hysteresis band and a minimum dwell time, which keep switching infrequent; in simulation the SNN is selected on about $90\%$ of windows.
Because the decoder is substrate-agnostic, the switch needs no retraining or rerouting and is invisible to the central side.

\textbf{Training.}
The non-differentiable spike function is trained via surrogate gradients~\cite{neftci2019surrogate} with backpropagation through time. A soft per-channel firing-rate cap discourages excessive firing during training.

\section{Experimental Evaluation}
\label{sec:experiments}

\subsection{Setup}

We evaluate on all 10 sub-datasets of the OpenFWI benchmark~\cite{openfwi}, spanning Vel (layered), Fault (faulted), and Style (complex) geological families, each at two complexity levels, totaling 24{,}000--60{,}000 training and 6{,}000--7{,}000 test samples per sub-dataset.
Each sample is a $1{,}000$-step waveform from $70$ receivers paired with a $70{\times}70$ velocity map.
We partition the receivers into $N{=}5$ edge nodes of $R{=}14$ each, with stride-$8$ pooling giving $T{=}125$ pooled steps and each encoder projecting to a $d{=}512$ latent token.
The central fusion and position-aware cross-attention decoder are inherited from~\cite{yuan2026epic}, and noise robustness is evaluated down to $\mathrm{SNR}_{\min}{=}10$\,dB.
The CNN baseline uses the convolutional encoder from~\cite{yuan2026epic} with the same decoder, fusion module, and training recipe.
Both encoders carry comparable total parameter counts ($13.99$\,M SNN vs $14.4$\,M CNN; $2.80$\,M vs $2.88$\,M per edge node), so any energy gap reflects the spike-driven versus dense computation pattern rather than a size difference.
The training recipe is AdamW ($\mathrm{lr}{=}3{\times}10^{-4}$, weight decay $10^{-4}$) on a $\tfrac{1}{2}\,\mathrm{L1}{+}\tfrac{1}{2}\,\mathrm{MSE}$ reconstruction loss, with a warmup multi-step schedule ($\gamma{=}0.97$), gradient clipping at $\|g\|_{2}{\leq}1$, and early stopping on validation SSIM with a patience of $85$ epochs at batch size $32$.
\emph{Firing rate} denotes the fraction of (channel, time step) pairs that produce a spike, averaged over the test set.

\subsection{Sparsity on Real Data}

\begin{figure}[t]
  \centering
  \includegraphics[width=0.78\columnwidth]{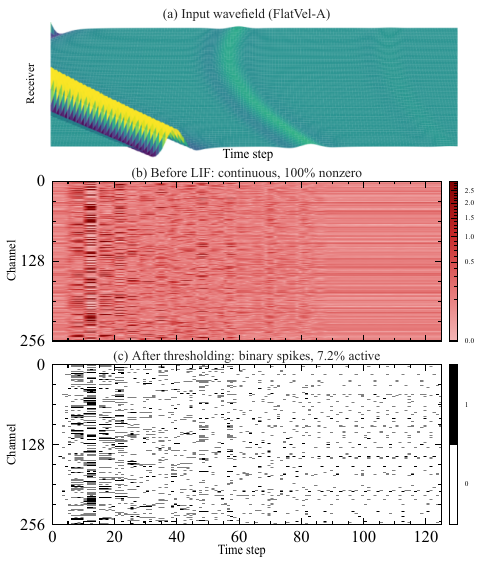}
  \Description{Three stacked heat maps over 125 time steps: the input wavefield across 70 receivers with curved arrival fronts, a dense conv-stem output that is nonzero everywhere across 256 channels, and a sparse binary spike raster of the same 256 channels with spikes concentrated near the wave arrivals.}
  \caption{From input to encoding on a FlatVel-A sample.
  \textbf{(a)}~Input wavefield (70 receivers $\times$ 125 steps after $8{\times}$ pooling).
  \textbf{(b)}~Conv stem output before the encoding LIF: every channel produces continuously nonzero output at every step.
  \textbf{(c)}~After the encoding LIF: binary spikes, 7.2\% active, concentrated during wave arrivals and nearly silent otherwise.}
  \label{fig:sparsity}
\end{figure}

The sparsity pattern observed in the synthetic experiment (Figure~\ref{fig:paradigm_zoo}) carries over to real sensor data.
Figure~\ref{fig:sparsity} shows a trained encoder processing a FlatVel-A seismic waveform: the conv stem produces nonzero output at 100\% of (channel, time step) positions, while the encoding LIF fires at only 7.2\%.
Across 10 datasets, the average firing rate ranges from 6.4\% to 12.4\% (mean 8.5\%). The sparsity is produced by the threshold primitive itself, not by external penalty regularization.

\begin{figure}[t]
  \centering
  \includegraphics[width=0.9\columnwidth]{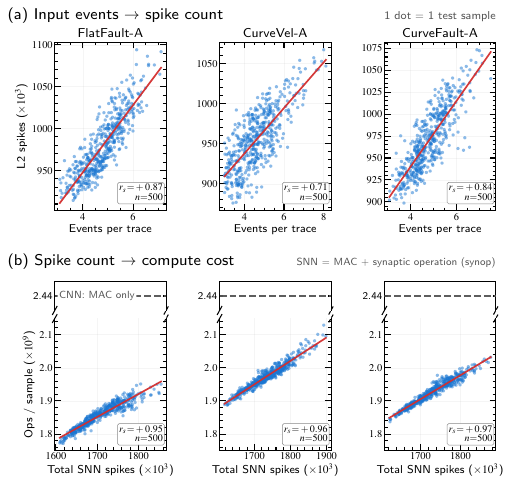}
  \Description{Two rows of three scatter plots for FlatFault-A, CurveVel-A, and CurveFault-A. Top row: spike count rises with the number of input events per trace along a fitted line. Bottom row: per-sample operation count rises linearly with total spike count, and all points lie below a dashed horizontal line marking the CNN's fixed MAC budget.}
  \caption{Spikes track input density and compute tracks spikes, on three representative datasets ($n{=}500$ test samples each).
  \textbf{(a)}~Per-sample input event count (per-trace signal peaks, above 30\% amplitude and spaced $\geq$20 steps) vs.\ ChannelLIF L2 spike count; Spearman $r_s$ between $+0.71$ and $+0.87$.
  \textbf{(b)}~Total SNN spike count vs.\ per-sample operation count; $r_s \geq +0.95$ because each spike triggers a fixed number of synaptic operations (synops). The dashed reference is the CNN encoder's input-independent dense MAC budget.}
  \label{fig:pps_closure}
\end{figure}

That sparsity translates directly into compute savings.
Figure~\ref{fig:pps_closure} closes the loop on three representative datasets: in panel~(a) the per-sample spike count correlates with input event density (Spearman $r_s \geq +0.71$), and in panel~(b) it maps near-linearly to the total per-sample operation count ($r_s \geq +0.95$) because each spike triggers a fixed number of synaptic operations.
Because synaptic operations on neuromorphic hardware are charged per spike arrival rather than per clock tick, this linear spike$\to$compute relationship carries over to the energy domain: the SNN encoder pays only for the spikes it emits.

\subsection{Reconstruction Quality and Noise Robustness}

\begin{figure*}[!tb]
  \centering
  \includegraphics[width=0.85\textwidth]{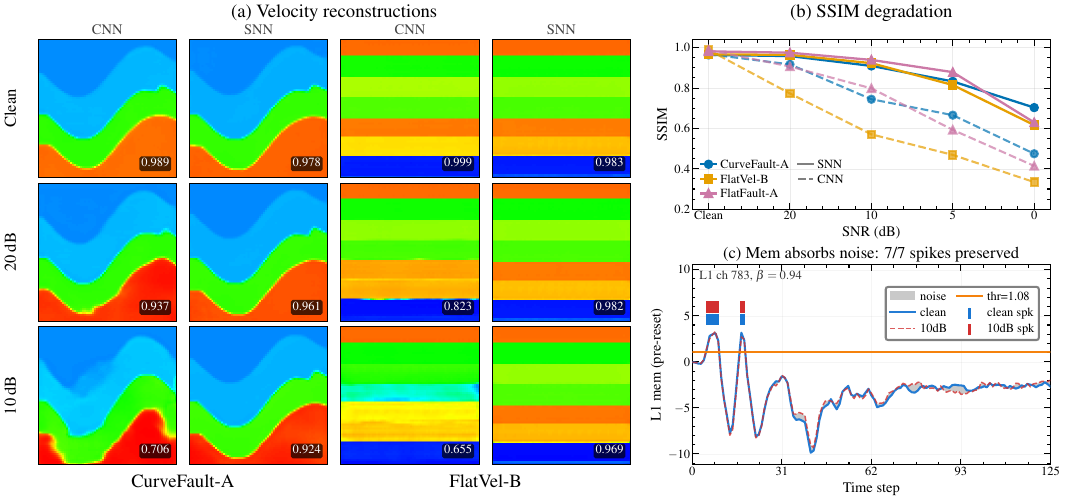}
  \Description{(a) A grid of velocity-map reconstructions for CurveFault-A and FlatVel-B at clean, 20 dB, and 10 dB noise; CNN maps blur at 10 dB while SNN maps keep the layer and fault structure. (b) SSIM versus SNR curves: SNN curves stay high while CNN curves fall steeply as noise increases. (c) Overlaid clean and 10 dB membrane traces of one channel with spike markers at the same seven time steps.}
  \caption{Noise robustness and its membrane-level mechanism.
  \textbf{(a)}~Reconstructed velocity maps for CurveFault-A and FlatVel-B at Clean / 20\,dB / 10\,dB, CNN and SNN side by side, per-sample SSIM in each panel.
  \textbf{(b)}~SSIM vs.\ SNR for three representative datasets (SNN solid, CNN dashed): the crossover occurs between Clean and 20\,dB and the gap widens as noise increases.
  \textbf{(c)}~One L1 channel ($\beta{=}0.94$, $\theta{=}1.08$): the clean and 10\,dB pre-reset membrane traces nearly overlap and cross the threshold at the same seven timesteps.}
  \label{fig:quality_energy}
\end{figure*}

\begin{table}[!htbp]
\caption{Reconstruction quality (SSIM\,$\uparrow$) under clean, moderate (20\,dB), and realistic (10\,dB) sensor noise. Bold = better per dataset per condition. As noise increases, the advantage shifts from CNN to SNN: 0/10 $\to$ 8/10 $\to$ \textbf{10/10}.}
\label{tab:main_results}
\centering
\footnotesize
\setlength{\tabcolsep}{1.8pt}
\begin{tabular}{@{}lcccccc@{}}
\toprule
 & \multicolumn{2}{c}{\textbf{Clean}} & \multicolumn{2}{c}{\textbf{20\,dB}} & \multicolumn{2}{c}{\textbf{10\,dB}} \\
\cmidrule(lr){2-3} \cmidrule(lr){4-5} \cmidrule(lr){6-7}
\textbf{Dataset} & \textbf{CNN} & \textbf{SNN} & \textbf{CNN} & \textbf{SNN} & \textbf{CNN} & \textbf{SNN} \\
\midrule
FlatVel-A      & \textbf{0.999} & 0.996 & 0.945 & \textbf{0.990} & 0.834 & \textbf{0.930} \\
FlatVel-B      & \textbf{0.987} & 0.966 & 0.773 & \textbf{0.964} & 0.571 & \textbf{0.923} \\
FlatFault-A    & \textbf{0.988} & 0.982 & 0.907 & \textbf{0.975} & 0.799 & \textbf{0.939} \\
FlatFault-B    & \textbf{0.860} & 0.776 & 0.732 & \textbf{0.767} & 0.591 & \textbf{0.693} \\
CurveVel-A     & \textbf{0.920} & 0.895 & 0.857 & \textbf{0.887} & 0.653 & \textbf{0.791} \\
CurveVel-B     & \textbf{0.835} & 0.769 & \textbf{0.801} & 0.768 & 0.682 & \textbf{0.741} \\
CurveFault-A   & \textbf{0.969} & 0.963 & 0.917 & \textbf{0.958} & 0.745 & \textbf{0.910} \\
CurveFault-B   & \textbf{0.760} & 0.648 & \textbf{0.642} & 0.636 & 0.518 & \textbf{0.601} \\
Style-A        & \textbf{0.978} & 0.907 & 0.645 & \textbf{0.835} & 0.420 & \textbf{0.728} \\
Style-B        & \textbf{0.915} & 0.796 & 0.603 & \textbf{0.748} & 0.316 & \textbf{0.647} \\
\midrule
\textbf{Avg}   & \textbf{0.921} & 0.870 & 0.782 & \textbf{0.853} & 0.613 & \textbf{0.790} \\
\bottomrule
\end{tabular}
\end{table}

Under clean conditions (Table~\ref{tab:main_results}), the CNN leads on all 10 datasets, with the SNN retaining 94.1\% of CNN quality on average.
Three datasets exceed 99\% retention, and on these moderate-complexity structures the SNN matches or beats the CNN in physical units (7.4 vs.\ 9.3\,m/s MAE on FlatVel-A; 32.8 vs.\ 35.3 on CurveFault-A).
The quality gap widens on the most complex structures (CurveFault-B 85\%, Style-B 87\%), with the SNN's MAE rising to $1.4$--$2.2{\times}$ that of the CNN on the hardest datasets.

Under noise, the ranking flips.
At 20\,dB the SNN leads on 8 of 10 datasets; at 10\,dB it leads on all 10 (Table~\ref{tab:main_results}).
The 10\,dB average gap is 0.177 SSIM in favor of the SNN (0.790 vs.\ 0.613). On Style-B the difference is striking: 0.647 vs.\ 0.316.
Figure~\ref{fig:quality_energy} visualizes this on two contrasting datasets.
At 10\,dB, CNN reconstructions lose structural coherence (CurveFault-A 0.706, FlatVel-B 0.655 SSIM), while the SNN preserves them at 0.924 and 0.969.
Panel~(c) illustrates the mechanism on a representative L1 channel: the clean and noisy pre-reset membrane traces nearly overlap (residual perturbation is only $\sim$10\% of the signal RMS), so both cross the learned threshold at the same seven timesteps. Spikes that the signal would emit still fire, and spikes that noise alone cannot provoke never appear.
Under the $10$\,dB input noise evaluated here, the SNN encoder therefore produces \emph{better} reconstructions than the CNN while using 91.5\% fewer operations.

\subsection{Energy Analysis}

At $8.5\%$ average firing rate the spike-driven layers issue roughly $11.8{\times}$ fewer synaptic operations than a dense equivalent would, a reduction that the trained encoder produces on its own.
On Loihi~2~\cite{orchard2021loihi2}, where synaptic operations are charged per spike arrival rather than per clock tick (Section~\ref{sec:req2}), this $11.8{\times}$ sparsity becomes proportional energy savings.

\textbf{Firing-rate budget.}
Retraining on CurveVel-A with a firing-rate target of $5\%$ and an increasing penalty weight, one encoder per setting, lowers the firing rate from $7.8\%$ to about $4\%$, a floor that a further $30{\times}$ increase in the penalty lowers by under $0.5$\,pp.
Clean SSIM stays within $1$\,pp across this sweep, so the gap to the dense CNN neither widens nor closes, while SSIM under $10$\,dB noise falls by about $3$\,pp as firing approaches the floor.
The task therefore has an irreducible spike budget, above which the deployed firing rate keeps a robustness margin.

\begin{figure}[!tb]
  \centering
  \includegraphics[width=\columnwidth]{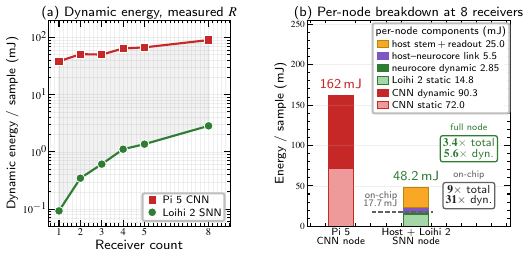}
  \Description{(a) Log-scale line plot of dynamic energy versus receiver count: the Pi 5 CNN line stays between about 40 and 90 mJ, while the Loihi 2 line rises from about 0.1 to 3 mJ. (b) Two stacked bars: the CNN node at 162 mJ split into dynamic and static parts, and the SNN node at 48 mJ split into host, link, neurocore, and static parts, with a dashed line at the 17.7 mJ on-chip boundary.}
  \caption{Measured energy on silicon, Pi~5 CNN encoder vs Loihi~2 SNN encoder.
  \textbf{(a)}~Dynamic energy per inference vs.\ receiver count ($\log$ scale).
  \textbf{(b)}~Per-node breakdown at 8 receivers. The dashed line is the on-chip boundary ($17.7$\,mJ; $9{\times}$ below the CNN node, $31{\times}$ in dynamic energy); the complete node is $3.4{\times}$ below in total and $5.6{\times}$ in dynamic energy.}
  \label{fig:energy_comparison}
\end{figure}

\textbf{Measured energy on a physical Loihi~2 chip.}
We deploy the SNN encoder on an Intel Loihi~2 chip by mapping the encoding LIF and the two ChannelLIF layers onto its event-driven neurocores while leaving the conv stem and readout projection on the host CPU.
We report the profiling metrics following the methodology of~\cite{gaurav2024legendre,gaurav2026multivariate}, averaged over multiple inferences.
We observe $17.65$\,mJ of on-chip energy and $2.85$\,mJ of dynamic (workload-driven) energy per 8-receiver input sample at a latency of $28.4$\,ms; static (always-on) energy accounts for the remaining $14.80$\,mJ.
The CNN baseline on an 8-receiver Raspberry~Pi~5 node consumes $162$\,mJ of total energy per sample at a comparable $27.3$\,ms latency (Table~\ref{tab:pi5_energy}), of which roughly $90$\,mJ is dynamic (the total less $P_{\mathrm{idle}}\cdot t$).
At the chip boundary Loihi~2 therefore delivers about $9{\times}$ lower per-sample energy and about $31{\times}$ lower dynamic, compute-driven energy.
The gap between the two ratios is Loihi~2's static floor: once the spike-driven work is this cheap, the always-on component dominates the chip's own envelope.
Latency is essentially matched ($28.4$ vs $27.3$\,ms), so this is energy proportionality rather than a speedup.
Figure~\ref{fig:energy_comparison}(a) confirms it across receiver counts: Loihi~2 dynamic energy grows with $R$ because each receiver adds proportional spike work, while the Pi~5 curve, dominated by always-on overhead, barely scales; this closes on silicon the spike-to-operation chain of Figure~\ref{fig:pps_closure}.

\textbf{Complete node accounting.}
The on-chip figure excludes the conv stem and readout on the host and the host--neurocore link.
Figure~\ref{fig:energy_comparison}(b) adds both, measured at the same 8-receiver setting: the host stem and readout consume $25.0$\,mJ ($7.8$\,mJ of it dynamic) and the host--neurocore link $5.5$\,mJ, so the complete SNN node consumes $48.2$\,mJ against $162.3$\,mJ for the CNN node, $3.4{\times}$ lower in total and $5.6{\times}$ lower in dynamic energy.
The temporally sparse stages run on Loihi~2, where energy scales with the firing rate; the dense stem and readout stay on the host because they carry no sparsity for an event-driven substrate to exploit.
Node latency is $28.4$\,ms on chip plus about $8$\,ms on the host, well within the one-second acquisition window.

Table~\ref{tab:autonomy_compare} extends the on-chip comparison across receiver counts $R\in\{1,2,4,8\}$ and applies the autonomy formula of Table~\ref{tab:pi5_energy} to the Loihi~2 board alone.
The per-sample energy gap is largest at one receiver (about $32{\times}$) and contracts to $9{\times}$ by eight, while the board's much lower idle draw lifts its projected autonomy from roughly $16$\,h on Pi~5 to roughly $82$\,h, a near-constant $5{\times}$ multiplier across all $R$; host draw is outside this board-level projection.

\textbf{Receiver count.}
Silicon is measured at 8 receivers because a single Loihi~2 board maps at most 8, whereas the OpenFWI configuration uses 14 per node.
Synaptic operations in the spike-driven stages scale near-linearly with receiver count (a ratio of $1.74$ from 8 to 14 receivers, counted on the trained encoder), giving about $5$\,mJ of dynamic energy at 14 receivers against roughly $135$\,mJ of dynamic energy for the CNN (linear extension of the Table~\ref{tab:pi5_energy} measurements).

\begin{table}[!htbp]
\caption[Per-sample comparison: Pi 5 CNN vs Loihi 2 SNN]{Per-sample latency, energy, and projected autonomy ($t_{\mathrm{bat}}$) on Pi~5 (CNN) and on a Loihi~2 board (SNN, on-chip: neurocores plus static board). Autonomy uses the formula of Table~\ref{tab:pi5_energy} with $P_{\mathrm{idle}}{=}2.64$\,W on Pi~5 and ${\approx}0.52$\,W on the Loihi~2 board.}
\label{tab:autonomy_compare}
\centering
\footnotesize
\setlength{\tabcolsep}{3pt}
\begin{tabular}{@{}rcccccc@{}}
\toprule
& \multicolumn{3}{c}{\textbf{Pi 5 CNN}} & \multicolumn{3}{c}{\textbf{Loihi 2 SNN (on-chip)}} \\
\cmidrule(lr){2-4}\cmidrule(lr){5-7}
\textbf{Recv} & \textbf{Lat} & \textbf{$E_{\mathrm{inf}}$} & \textbf{$t_{\mathrm{bat}}$} & \textbf{Lat} & \textbf{$E_{\mathrm{inf}}$} & \textbf{$t_{\mathrm{bat}}$} \\
              & (ms) & (mJ) & (h) & (ms) & (mJ) & (h) \\
\midrule
1 & 13.8 &  74.7 & 15.9 &  4.3 &  2.3 & 82.7 \\
2 & 15.6 &  92.4 & 15.8 & 12.3 &  6.7 & 82.0 \\
4 & 20.0 & 117.1 & 15.7 & 12.6 &  7.7 & 81.9 \\
8 & 27.3 & 162.3 & 15.4 & 28.4 & 17.7 & 80.4 \\
\bottomrule
\end{tabular}
\end{table}

\subsection{Heterogeneous Edge Mixer}
\label{sec:hetero_mixer}

The problem statement in Section~\ref{sec:system_design} allowed the edge substrate to be heterogeneous from the start: each edge node can run a CNN encoder on a CPU/GPU host or a spiking encoder on Loihi~2, and the same central cross-attention decoder serves any combination unchanged.
We call this capability the \emph{heterogeneous edge mixer}.

\begin{figure}[!tbp]
  \centering
  \includegraphics[width=\columnwidth]{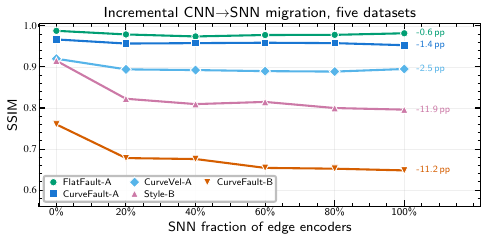}
  \Description{Line plot of SSIM versus the fraction of SNN edge encoders for five datasets. The FlatFault-A, CurveFault-A, and CurveVel-A lines stay nearly flat between 0.88 and 0.99; the Style-B and CurveFault-B lines drop sharply at the first substitution and then decline gently toward the all-SNN value.}
  \caption{The heterogeneous edge mixer on five OpenFWI datasets. Each point replaces one more of the five CNN edge encoders with an SNN encoder; right-hand labels give the all-SNN change from all-CNN. On easy-to-moderate scenes the curve is nearly flat; on the hardest scenes the mix spans the standalone CNN--SNN gap.}
  \label{fig:migration}
\end{figure}

\emph{(i) Incremental capital expenditure.}
An operator with an existing CNN-on-CPU array can capture neuromorphic energy savings one node at a time; Figure~\ref{fig:migration} quantifies this on five datasets spanning easy to hard scenes.
On the easy-to-moderate scenes (FlatFault-A, CurveFault-A, CurveVel-A) every mix stays within a few pp of the all-CNN baseline, so the upgrade can be amortized over any schedule.
On the two hardest scenes (CurveFault-B, Style-B) the mixes span the standalone CNN--SNN gap of Table~\ref{tab:main_results}; the decoder still serves every configuration, and the node ratio there sets how much of the energy saving is taken at what quality.

\emph{(ii) Substrate-generation flexibility.}
The same property lets one installed array mix neuromorphic chip generations or vendors with conventional fallbacks, with Figure~\ref{fig:migration} bounding the cost of any such substitution per scene.

\section{Conclusion}
\label{sec:conclusion}

Temporal sparsity in scientific sensor data is a computational resource, not just a target for compression.
An LIF encoder that emits \emph{spikes as needed} harvests it from both sides of the edge budget: the threshold turns signal sparsity into synaptic-operation reductions that neuromorphic hardware returns as energy savings, and the same leaky integration attenuates sensor noise below the spike threshold.
On 10 OpenFWI datasets the encoder retains $94.1\%$ of CNN quality at $8.5\%$ firing rate and surpasses the CNN on all 10 under $10$\,dB noise; on Loihi~2 silicon the complete 8-receiver node consumes $48$\,mJ per inference, $3.4{\times}$ below the Raspberry~Pi~5 CNN node ($9{\times}$ at the chip boundary).
The substrate-agnostic decoder lets operators migrate the fleet in stages and lets a node switch encoder mode as noise and energy evolve.

\begin{acks}
This work was supported in part by the National Science Foundation under Grants CCF-1750450, ECCS-1731928, ECCS-2128594, ECCS-2314813, CCF-1937487, and OAC-2513431.
We gratefully acknowledge the support of resources provided by the Office of Research Computing at George Mason University.
\end{acks}

\bibliographystyle{ACM-Reference-Format}
\bibliography{refs}


\begin{thebibliography}{23}


\ifx \showCODEN    \undefined \def \showCODEN     #1{\unskip}     \fi
\ifx \showISBNx    \undefined \def \showISBNx     #1{\unskip}     \fi
\ifx \showISBNxiii \undefined \def \showISBNxiii  #1{\unskip}     \fi
\ifx \showISSN     \undefined \def \showISSN      #1{\unskip}     \fi
\ifx \showLCCN     \undefined \def \showLCCN      #1{\unskip}     \fi
\ifx \shownote     \undefined \def \shownote      #1{#1}          \fi
\ifx \showarticletitle \undefined \def \showarticletitle #1{#1}   \fi
\ifx \showURL      \undefined \def \showURL       {\relax}        \fi
\providecommand\bibfield[2]{#2}
\providecommand\bibinfo[2]{#2}
\providecommand\natexlab[1]{#1}
\providecommand\showeprint[2][]{arXiv:#2}

\bibitem[Akopyan et~al\mbox{.}(2015)]%
        {akopyan2015truenorth}
\bibfield{author}{\bibinfo{person}{Filipp Akopyan}, \bibinfo{person}{Jun
  Sawada}, \bibinfo{person}{Andrew Cassidy}, \bibinfo{person}{Rodrigo
  Alvarez-Icaza}, \bibinfo{person}{John Arthur}, \bibinfo{person}{Paul
  Merolla}, \bibinfo{person}{Nabil Imam}, \bibinfo{person}{Yutaka Nakamura},
  \bibinfo{person}{Pallab Datta}, \bibinfo{person}{Gi-Joon Nam},
  \bibinfo{person}{Brian Taba}, \bibinfo{person}{Michael Beakes},
  \bibinfo{person}{Bernard Brezzo}, \bibinfo{person}{Jente~B. Kuang},
  \bibinfo{person}{Rajit Manohar}, \bibinfo{person}{William~P. Risk},
  \bibinfo{person}{Bryan Jackson}, {and} \bibinfo{person}{Dharmendra~S.
  Modha}.} \bibinfo{year}{2015}\natexlab{}.
\newblock \showarticletitle{{TrueNorth}: Design and tool flow of a 65 {mW} 1
  million neuron programmable neurosynaptic chip}.
\newblock \bibinfo{journal}{\emph{IEEE Transactions on Computer-Aided Design of
  Integrated Circuits and Systems}} \bibinfo{volume}{34}, \bibinfo{number}{10}
  (\bibinfo{year}{2015}), \bibinfo{pages}{1537--1557}.
\newblock
\href{https://doi.org/10.1109/TCAD.2015.2474396}{doi:\nolinkurl{10.1109/TCAD.2015.2474396}}


\bibitem[Amir et~al\mbox{.}(2017)]%
        {amir2017low}
\bibfield{author}{\bibinfo{person}{Arnon Amir}, \bibinfo{person}{Brian Taba},
  \bibinfo{person}{David Berg}, \bibinfo{person}{Timothy Melano},
  \bibinfo{person}{Jeffrey McKinstry}, \bibinfo{person}{Carmelo Di~Nolfo},
  \bibinfo{person}{Tapan Nayak}, \bibinfo{person}{Alexander Andreopoulos},
  \bibinfo{person}{Guillaume Garreau}, \bibinfo{person}{Marcela Mendoza},
  \bibinfo{person}{Jeff Kusnitz}, \bibinfo{person}{Michael Debole},
  \bibinfo{person}{Steve Esser}, \bibinfo{person}{Tobi Delbruck},
  \bibinfo{person}{Myron Flickner}, {and} \bibinfo{person}{Dharmendra Modha}.}
  \bibinfo{year}{2017}\natexlab{}.
\newblock \showarticletitle{A low power, fully event-based gesture recognition
  system}. In \bibinfo{booktitle}{\emph{CVPR}}. \bibinfo{pages}{7388--7397}.
\newblock
\href{https://doi.org/10.1109/CVPR.2017.781}{doi:\nolinkurl{10.1109/CVPR.2017.781}}


\bibitem[Castagnetti et~al\mbox{.}(2023)]%
        {jaouen2023spiden}
\bibfield{author}{\bibinfo{person}{Andrea Castagnetti}, \bibinfo{person}{Alain
  Pegatoquet}, {and} \bibinfo{person}{Beno{\^i}t Miramond}.}
  \bibinfo{year}{2023}\natexlab{}.
\newblock \showarticletitle{{SPIDEN}: Deep Spiking Neural Networks for
  Efficient Image Denoising}.
\newblock \bibinfo{journal}{\emph{Frontiers in Neuroscience}}
  \bibinfo{volume}{17} (\bibinfo{year}{2023}), \bibinfo{pages}{1224457}.
\newblock
\href{https://doi.org/10.3389/fnins.2023.1224457}{doi:\nolinkurl{10.3389/fnins.2023.1224457}}


\bibitem[Davies et~al\mbox{.}(2021)]%
        {davies2021loihi}
\bibfield{author}{\bibinfo{person}{Mike Davies}, \bibinfo{person}{Andreas
  Wild}, \bibinfo{person}{Garrick Orchard}, \bibinfo{person}{Yulia
  Sandamirskaya}, \bibinfo{person}{Gabriel A.~Fonseca Guerra},
  \bibinfo{person}{Prasad Joshi}, \bibinfo{person}{Philipp Plank}, {and}
  \bibinfo{person}{Sumedh~R. Risbud}.} \bibinfo{year}{2021}\natexlab{}.
\newblock \showarticletitle{Advancing neuromorphic computing with {Loihi}: A
  survey of results and outlook}.
\newblock \bibinfo{journal}{\emph{Proc. IEEE}} \bibinfo{volume}{109},
  \bibinfo{number}{5} (\bibinfo{year}{2021}), \bibinfo{pages}{911--934}.
\newblock
\href{https://doi.org/10.1109/JPROC.2021.3067593}{doi:\nolinkurl{10.1109/JPROC.2021.3067593}}


\bibitem[Deng et~al\mbox{.}(2022)]%
        {openfwi}
\bibfield{author}{\bibinfo{person}{Chengyuan Deng}, \bibinfo{person}{Shihang
  Feng}, \bibinfo{person}{Hanchen Wang}, \bibinfo{person}{Xitong Zhang},
  \bibinfo{person}{Peng Jin}, \bibinfo{person}{Yinan Feng},
  \bibinfo{person}{Qili Zeng}, \bibinfo{person}{Yinpeng Chen}, {and}
  \bibinfo{person}{Youzuo Lin}.} \bibinfo{year}{2022}\natexlab{}.
\newblock \showarticletitle{{OpenFWI}: Large-scale multi-structural benchmark
  datasets for full waveform inversion}. In \bibinfo{booktitle}{\emph{Advances
  in Neural Information Processing Systems 35 (NeurIPS 2022), Datasets and
  Benchmarks Track}}.
\newblock


\bibitem[Fang et~al\mbox{.}(2021)]%
        {fang2021plif}
\bibfield{author}{\bibinfo{person}{Wei Fang}, \bibinfo{person}{Zhaofei Yu},
  \bibinfo{person}{Yanqi Chen}, \bibinfo{person}{Timothée Masquelier},
  \bibinfo{person}{Tiejun Huang}, {and} \bibinfo{person}{Yonghong Tian}.}
  \bibinfo{year}{2021}\natexlab{}.
\newblock \showarticletitle{Incorporating learnable membrane time constant to
  enhance learning of spiking neural networks}. In
  \bibinfo{booktitle}{\emph{ICCV}}. \bibinfo{pages}{2641--2651}.
\newblock
\href{https://doi.org/10.1109/ICCV48922.2021.00266}{doi:\nolinkurl{10.1109/ICCV48922.2021.00266}}


\bibitem[Furber et~al\mbox{.}(2014)]%
        {furber2014spinnaker}
\bibfield{author}{\bibinfo{person}{Steve~B Furber}, \bibinfo{person}{Francesco
  Galluppi}, \bibinfo{person}{Steve Temple}, {and} \bibinfo{person}{Luis~A
  Plana}.} \bibinfo{year}{2014}\natexlab{}.
\newblock \showarticletitle{The {SpiNNaker} Project}.
\newblock \bibinfo{journal}{\emph{Proc. IEEE}} \bibinfo{volume}{102},
  \bibinfo{number}{5} (\bibinfo{year}{2014}), \bibinfo{pages}{652--665}.
\newblock
\href{https://doi.org/10.1109/JPROC.2014.2304638}{doi:\nolinkurl{10.1109/JPROC.2014.2304638}}


\bibitem[Gaurav et~al\mbox{.}(2026)]%
        {gaurav2026multivariate}
\bibfield{author}{\bibinfo{person}{Ramashish Gaurav}, \bibinfo{person}{Sujata
  Sinha}, \bibinfo{person}{Chunxiao Lin}, \bibinfo{person}{Terrence~C.
  Stewart}, \bibinfo{person}{Lingjia Liu}, {and} \bibinfo{person}{Yang Yi}.}
  \bibinfo{year}{2026}\natexlab{}.
\newblock \showarticletitle{Multivariate {Legendre-SNN} on {Loihi-2} for Time
  Series Classification and {5G} Jamming Detection}.
\newblock \bibinfo{journal}{\emph{{IEEE} Transactions on Circuits and Systems
  for Artificial Intelligence}} \bibinfo{volume}{3}, \bibinfo{number}{4}
  (\bibinfo{year}{2026}), \bibinfo{pages}{274--286}.
\newblock
\href{https://doi.org/10.1109/TCASAI.2026.3658587}{doi:\nolinkurl{10.1109/TCASAI.2026.3658587}}


\bibitem[Gaurav et~al\mbox{.}(2024)]%
        {gaurav2024legendre}
\bibfield{author}{\bibinfo{person}{Ramashish Gaurav},
  \bibinfo{person}{Terrence~C. Stewart}, {and} \bibinfo{person}{Yang Yi}.}
  \bibinfo{year}{2024}\natexlab{}.
\newblock \showarticletitle{{Legendre-SNN} on {Loihi-2}: Evaluation and
  insights}. In \bibinfo{booktitle}{\emph{{NeurIPS} 2024 Workshop on Machine
  Learning with New Compute Paradigms}}.
\newblock


\bibitem[Henkes et~al\mbox{.}(2024)]%
        {henkes2024snn_regression}
\bibfield{author}{\bibinfo{person}{Alexander Henkes}, \bibinfo{person}{Jason~K
  Eshraghian}, {and} \bibinfo{person}{Henning Wessels}.}
  \bibinfo{year}{2024}\natexlab{}.
\newblock \showarticletitle{Spiking neural networks for nonlinear regression}.
\newblock \bibinfo{journal}{\emph{Royal Society Open Science}}
  \bibinfo{volume}{11}, \bibinfo{number}{5} (\bibinfo{year}{2024}),
  \bibinfo{pages}{231606}.
\newblock
\href{https://doi.org/10.1098/rsos.231606}{doi:\nolinkurl{10.1098/rsos.231606}}


\bibitem[Horowitz(2014)]%
        {horowitz2014energy}
\bibfield{author}{\bibinfo{person}{Mark Horowitz}.}
  \bibinfo{year}{2014}\natexlab{}.
\newblock \showarticletitle{1.1 Computing's energy problem (and what we can do
  about it)}. In \bibinfo{booktitle}{\emph{IEEE International Solid-State
  Circuits Conference (ISSCC)}}. \bibinfo{pages}{10--14}.
\newblock


\bibitem[Lemaire et~al\mbox{.}(2022)]%
        {lemaire2022synops}
\bibfield{author}{\bibinfo{person}{Edgar Lemaire}, \bibinfo{person}{Lo{\"\i}c
  Cordone}, \bibinfo{person}{Andrea Castagnetti},
  \bibinfo{person}{Pierre-Emmanuel Novac}, \bibinfo{person}{Jonathan Courtois},
  {and} \bibinfo{person}{Beno{\^\i}t Miramond}.}
  \bibinfo{year}{2022}\natexlab{}.
\newblock \showarticletitle{An analytical estimation of spiking neural networks
  energy efficiency}. In \bibinfo{booktitle}{\emph{ICONIP}}.
\newblock


\bibitem[Neftci et~al\mbox{.}(2019)]%
        {neftci2019surrogate}
\bibfield{author}{\bibinfo{person}{Emre~O Neftci}, \bibinfo{person}{Hesham
  Mostafa}, {and} \bibinfo{person}{Friedemann Zenke}.}
  \bibinfo{year}{2019}\natexlab{}.
\newblock \showarticletitle{Surrogate gradient learning in spiking neural
  networks: Bringing the power of gradient-based optimization to spiking neural
  networks}.
\newblock \bibinfo{journal}{\emph{IEEE Signal Processing Magazine}}
  \bibinfo{volume}{36}, \bibinfo{number}{6} (\bibinfo{year}{2019}),
  \bibinfo{pages}{51--63}.
\newblock
\href{https://doi.org/10.1109/MSP.2019.2931595}{doi:\nolinkurl{10.1109/MSP.2019.2931595}}


\bibitem[Orchard et~al\mbox{.}(2021)]%
        {orchard2021loihi2}
\bibfield{author}{\bibinfo{person}{Garrick Orchard}, \bibinfo{person}{E.~Paxon
  Frady}, \bibinfo{person}{Daniel Ben~Dayan Rubin}, \bibinfo{person}{Sophia
  Sanborn}, \bibinfo{person}{Sumit~Bam Shrestha}, \bibinfo{person}{Friedrich~T.
  Sommer}, {and} \bibinfo{person}{Mike Davies}.}
  \bibinfo{year}{2021}\natexlab{}.
\newblock \showarticletitle{Efficient Neuromorphic Signal Processing with
  {Loihi 2}}.
\newblock \bibinfo{journal}{\emph{arXiv preprint arXiv:2111.03746}}
  (\bibinfo{year}{2021}).
\newblock


\bibitem[{Raspberry Pi Foundation}(2023)]%
        {rpi5}
\bibfield{author}{\bibinfo{person}{{Raspberry Pi Foundation}}.}
  \bibinfo{year}{2023}\natexlab{}.
\newblock \bibinfo{title}{{Raspberry Pi 5}}.
\newblock
  \bibinfo{howpublished}{\url{https://www.raspberrypi.com/products/raspberry-pi-5/}}.
\newblock
\newblock
\shownote{Official product page; recommended PSU rated 5\,V / 5\,A (25\,W)}.


\bibitem[{Samsung SDI Co., Ltd.}(2015)]%
        {samsung30q}
\bibfield{author}{\bibinfo{person}{{Samsung SDI Co., Ltd.}}}
  \bibinfo{year}{2015}\natexlab{}.
\newblock \bibinfo{title}{{INR18650-30Q} 3.0\,Ah lithium-ion cylindrical cell
  datasheet}.
\newblock
\newblock
\shownote{3.0\,Ah nominal capacity at 3.6\,V nominal voltage (10.8\,Wh per
  cell)}.


\bibitem[Song et~al\mbox{.}(2024)]%
        {jiang2024esdnet}
\bibfield{author}{\bibinfo{person}{Tianyu Song}, \bibinfo{person}{Guiyue Jin},
  \bibinfo{person}{Pengpeng Li}, \bibinfo{person}{Kui Jiang},
  \bibinfo{person}{Xiang Chen}, {and} \bibinfo{person}{Jiyu Jin}.}
  \bibinfo{year}{2024}\natexlab{}.
\newblock \showarticletitle{Learning A Spiking Neural Network for Efficient
  Image Deraining}. In \bibinfo{booktitle}{\emph{Proceedings of the
  International Joint Conference on Artificial Intelligence (IJCAI)}}.
  \bibinfo{pages}{1254--1262}.
\newblock


\bibitem[Stoffel and Tandale(2024)]%
        {stoffel2024snn_neuromorphic}
\bibfield{author}{\bibinfo{person}{Marcus Stoffel} {and}
  \bibinfo{person}{Saurabh~Balkrishna Tandale}.}
  \bibinfo{year}{2024}\natexlab{}.
\newblock \showarticletitle{Spiking neural networks for nonlinear regression of
  complex transient signals on sustainable neuromorphic processors}.
\newblock \bibinfo{journal}{\emph{npj Unconventional Computing}}
  \bibinfo{volume}{1}, \bibinfo{number}{1} (\bibinfo{year}{2024}),
  \bibinfo{pages}{2}.
\newblock
\href{https://doi.org/10.1038/s44335-024-00002-4}{doi:\nolinkurl{10.1038/s44335-024-00002-4}}


\bibitem[Wu and Lin(2020)]%
        {wu2019inversionnet}
\bibfield{author}{\bibinfo{person}{Yue Wu} {and} \bibinfo{person}{Youzuo Lin}.}
  \bibinfo{year}{2020}\natexlab{}.
\newblock \showarticletitle{{InversionNet}: An Efficient and Accurate
  Data-Driven Full Waveform Inversion}.
\newblock \bibinfo{journal}{\emph{IEEE Transactions on Computational Imaging}}
  \bibinfo{volume}{6} (\bibinfo{year}{2020}), \bibinfo{pages}{419--433}.
\newblock
\href{https://doi.org/10.1109/TCI.2019.2956866}{doi:\nolinkurl{10.1109/TCI.2019.2956866}}


\bibitem[Yao et~al\mbox{.}(2022)]%
        {yao2022glif}
\bibfield{author}{\bibinfo{person}{Xingting Yao}, \bibinfo{person}{Fanrong Li},
  \bibinfo{person}{Zitao Mo}, {and} \bibinfo{person}{Jian Cheng}.}
  \bibinfo{year}{2022}\natexlab{}.
\newblock \showarticletitle{GLIF: A Unified Gated Leaky Integrate-and-Fire
  Neuron for Spiking Neural Networks}. In \bibinfo{booktitle}{\emph{NeurIPS}}.
\newblock


\bibitem[Yin et~al\mbox{.}(2021)]%
        {yin2021spiking}
\bibfield{author}{\bibinfo{person}{Bojian Yin}, \bibinfo{person}{Federico
  Corradi}, {and} \bibinfo{person}{Sander~M Boht{\'e}}.}
  \bibinfo{year}{2021}\natexlab{}.
\newblock \showarticletitle{Accurate and efficient time-domain classification
  with adaptive spiking recurrent neural networks}.
\newblock \bibinfo{journal}{\emph{Nature Machine Intelligence}}
  \bibinfo{volume}{3}, \bibinfo{number}{10} (\bibinfo{year}{2021}),
  \bibinfo{pages}{905--913}.
\newblock
\href{https://doi.org/10.1038/s42256-021-00397-w}{doi:\nolinkurl{10.1038/s42256-021-00397-w}}


\bibitem[Yuan et~al\mbox{.}(2026)]%
        {yuan2026epic}
\bibfield{author}{\bibinfo{person}{Yuchen Yuan}, \bibinfo{person}{Junhuan
  Yang}, \bibinfo{person}{Hao Wan}, \bibinfo{person}{Yipei Liu},
  \bibinfo{person}{Hanhan Wu}, \bibinfo{person}{Youzuo Lin}, {and}
  \bibinfo{person}{Lei Yang}.} \bibinfo{year}{2026}\natexlab{}.
\newblock \showarticletitle{Two Teachers Better Than One: Hardware-Physics
  Co-Guided Distributed Scientific Machine Learning}. In
  \bibinfo{booktitle}{\emph{Proceedings of the 63rd ACM/IEEE Design Automation
  Conference (DAC)}}.
\newblock
\newblock
\shownote{arXiv:2603.09032}.


\bibitem[Zhang et~al\mbox{.}(2025)]%
        {zhang2025dalif}
\bibfield{author}{\bibinfo{person}{Tianqing Zhang}, \bibinfo{person}{Kairong
  Yu}, \bibinfo{person}{Jian Zhang}, {and} \bibinfo{person}{Hongwei Wang}.}
  \bibinfo{year}{2025}\natexlab{}.
\newblock \showarticletitle{{DA-LIF}: Dual Adaptive Leaky Integrate-and-Fire
  Model for Deep Spiking Neural Networks}. In
  \bibinfo{booktitle}{\emph{ICASSP}}. \bibinfo{pages}{1--5}.
\newblock
\href{https://doi.org/10.1109/ICASSP49660.2025.10888909}{doi:\nolinkurl{10.1109/ICASSP49660.2025.10888909}}


\end{thebibliography}

\end{document}